%% file: main.tex
\documentclass[10pt,twocolumn,letterpaper]{article}
\usepackage[pagenumbers]{cvpr}
\usepackage[letterpaper,margin=0.985in,heightrounded]{geometry}
\usepackage[T1]{fontenc}
\usepackage{amsmath,amssymb,array,booktabs,microtype,flafter}
\usepackage{xcolor,colortbl}
\definecolor{HybridRowShade}{gray}{0.93}

\makeatletter
\def\cvprsection{\@startsection {section}{1}{\z@}
   {-9pt plus -1.5pt minus -2pt}{5.5pt} {\large\bf}}
\def\cvprsubsection{\@startsection {subsection}{2}{\z@}
   {-7pt plus -1pt minus -1.5pt}{4pt} {\elvbf}}
\renewcommand\paragraph{\@startsection{paragraph}{4}{\z@}
   {3.5pt plus 1pt minus 0.5pt}{-0.5em}{\normalfont\normalsize\bfseries}}
\g@addto@macro\normalsize{%
  \setlength{\abovedisplayskip}{6pt plus 2pt minus 1.5pt}%
  \setlength{\belowdisplayskip}{6pt plus 2pt minus 1.5pt}%
  \setlength{\abovedisplayshortskip}{3pt plus 1.5pt minus 1pt}%
  \setlength{\belowdisplayshortskip}{4.5pt plus 1.5pt minus 1pt}%
}
\makeatother

\usepackage[noshrink]{flushend}
\definecolor{linkblue}{rgb}{0.15,0.42,0.68}
\usepackage[
  colorlinks=true,
  linkcolor=linkblue,
  citecolor=linkblue,
  urlcolor=linkblue,
  pdftitle={HybridRSC: Compact Gated CNN-Attention Networks for Fine-Grained Road Surface Classification},
  pdfauthor={Jinbo Lv, Junzhi Zhang, Chengkun He, Ruihai Ma, Dongsheng Sun, Yan Wu, Shijie Zhao, Minghui Chen, Yuhong Jiang, Xinhan Li, Chen Cai, Tianyi Lu, Shanxing Zhang, Yan'an Zhang},
  pdfsubject={Road Surface Classification}
]{hyperref}


\newcommand{\sd}[1]{\textsubscript{\fontsize{5.2}{5.5}\selectfont\textpm#1}}
\newcommand{\ReserveConclusionSpace}{}
\newcommand{\RunInHeading}[1]{\paragraph{#1.}}
\newenvironment{keywords}{\par\small\noindent\textbf{Index Terms---}\ }{\par}

\input{tables}

\title{\vspace{-8pt}HybridRSC: Compact Gated CNN--Attention Networks for Fine-Grained Road Surface Classification\vspace{-6pt}}
\author{%
{\normalsize Jinbo Lv$^{a}$, Junzhi Zhang$^{a,b,*}$, Chengkun He$^{a,b}$, Ruihai Ma$^{a,b}$, Dongsheng Sun$^{b}$, Yan Wu$^{c,d}$, Shijie Zhao$^{a,b}$,}\\[-0.5pt]
{\normalsize Minghui Chen$^{a}$, Yuhong Jiang$^{a}$, Xinhan Li$^{a}$, Chen Cai$^{e}$, Tianyi Lu$^{e}$, Shanxing Zhang$^{e}$, Yan'an Zhang$^{b,*}$}\\[3pt]
{\scriptsize $^{a}$School of Vehicle and Mobility, Tsinghua University, Beijing, China}\\[-1pt]
{\scriptsize $^{b}$State Key Laboratory of Intelligent Green Vehicle and Mobility, Tsinghua University, Beijing, China}\\[-1pt]
{\scriptsize $^{c}$State Key Laboratory of High Density Electromagnetic Power and Systems, Institute of Electrical Engineering, Chinese Academy of Sciences, Beijing, China}\\[-1pt]
{\scriptsize $^{d}$University of Chinese Academy of Sciences, Beijing, China}\\[-1pt]
{\scriptsize $^{e}$Chongqing Changan Automobile Co., Ltd., Chongqing, China}\\[-1pt]
{\scriptsize $^{*}$Corresponding authors: thu\_znqzd@163.com}\vspace{-12pt}%
}

\begin{document}
\flushbottom
\maketitle
\input{manuscript}
\enlargethispage{10pt}
\section*{Acknowledgment}
This work was supported in part by the National Natural Science Foundation of China under Grant 52602709, and in part by Chongqing Changan Automobile Co., Ltd.\ under Project ``Research on Core Control Algorithms Based on EMB and In-Wheel Motors'' (25C0E20010).
\raggedend
\clearpage
\flushend
{\footnotesize\interlinepenalty=10000
\bibliographystyle{IEEEtran}
\bibliography{references}
}
\end{document}

%% file: tables.tex
\newcommand{\ExternalComparisonRows}{
\multicolumn{11}{c}{\textbf{Tiny (T): $\le 1.8$\,M}} \\
\midrule
MobileViT-XXS~\cite{mehta2022mobilevit} & \textbf{0.960} & 88.89 & 86.17 & 85.61 & 0.310 & 2.831 & 2901 & 5.86\sd{0.20} & 6.06\sd{0.21} & 435.7 \\
EdgeNeXt-XXS~\cite{maaz2022edgenext} & 1.163 & 90.75 & 88.49 & 88.07 & \textbf{0.200} & 2.509 & 3169 & 5.35\sd{0.23} & 5.52\sd{0.29} & 295.6 \\
RSPNet-S~\cite{long2026rspnet} & 1.515 & 91.38 & 88.09 & 88.77 & 0.244 & 5.911 & 2717 & 9.44\sd{0.13} & 9.93\sd{0.09} & 424.8 \\
\rowcolor{HybridRowShade}
\textbf{HybridRSC-T} & 1.537 & \textbf{91.72} & \textbf{89.71} & \textbf{89.21} & 0.274 & \textbf{2.308} & \textbf{5756} & \textbf{5.26\sd{0.19}} & \textbf{5.39\sd{0.19}} & \textbf{289.9} \\
\midrule
\multicolumn{11}{c}{\textbf{Small (S): $1.8$--$3.0$\,M}} \\
\midrule
MobileViT-XS~\cite{mehta2022mobilevit} & \textbf{1.943} & 90.31 & 87.95 & 87.42 & 0.792 & 6.138 & 1352 & 6.27\sd{0.20} & 6.72\sd{0.07} & 1027.5 \\
EdgeNeXt-XS~\cite{maaz2022edgenext} & 2.149 & 91.86 & 89.75 & 89.50 & 0.413 & 3.003 & 3332 & 5.89\sd{0.23} & 10.27\sd{3.72} & 365.7 \\
RSPNet-M~\cite{long2026rspnet} & 2.292 & 91.85 & 88.73 & 89.37 & \textbf{0.357} & 6.055 & 2548 & 9.70\sd{0.09} & 10.11\sd{0.06} & 486.7 \\
\rowcolor{HybridRowShade}
\textbf{HybridRSC-S} & 2.206 & \textbf{92.18} & \textbf{90.18} & \textbf{89.80} & 0.380 & \textbf{2.337} & \textbf{5222} & \textbf{5.23\sd{0.18}} & \textbf{5.42\sd{0.14}} & \textbf{292.5} \\
\midrule
\multicolumn{11}{c}{\textbf{Medium (M): $3.0$--$5.5$\,M}} \\
\midrule
ConvNeXt V2-Atto~\cite{woo2023convnextv2} & \textbf{3.396} & 91.92 & 89.68 & 89.52 & 0.552 & \textbf{2.063} & 2445 & \textbf{4.99\sd{0.20}} & \textbf{5.12\sd{0.22}} & 560.4 \\
RSPNet-L~\cite{long2026rspnet} & 3.877 & 92.05 & 89.18 & 89.72 & 0.551 & 7.164 & 1959 & 10.90\sd{0.11} & 11.28\sd{0.15} & 550.2 \\
EfficientNet-B0~\cite{tan2019efficientnet} & 4.042 & 92.54 & 90.36 & 90.26 & \textbf{0.398} & 3.071 & 2126 & 5.92\sd{0.18} & 6.27\sd{0.25} & 838.7 \\
ConvNeXt V2-Femto~\cite{woo2023convnextv2} & 4.859 & 91.95 & 89.68 & 89.62 & 0.785 & 2.129 & 1959 & 5.03\sd{0.21} & 5.18\sd{0.18} & 660.9 \\
MobileViT-S~\cite{mehta2022mobilevit} & 4.955 & 91.22 & 88.86 & 88.50 & 1.546 & 3.013 & 1001 & 5.95\sd{0.20} & 6.22\sd{0.33} & 1039.0 \\
EdgeNeXt-Small~\cite{maaz2022edgenext} & 5.290 & 92.26 & 90.11 & 89.94 & 0.967 & 5.191 & 2132 & 5.94\sd{0.19} & 6.30\sd{0.34} & 514.5 \\
\rowcolor{HybridRowShade}
\textbf{HybridRSC-M} & 3.906 & \textbf{92.64} & \textbf{90.73} & \textbf{90.42} & 0.644 & 2.429 & \textbf{4324} & 5.33\sd{0.21} & 5.47\sd{0.21} & \textbf{311.3} \\
\midrule
\multicolumn{11}{c}{\textbf{Large (L): $5.5$--$11.0$\,M}} \\
\midrule
EfficientNetV2-B0~\cite{tan2021efficientnetv2} & \textbf{5.893} & 92.71 & 90.57 & 90.47 & 0.726 & 4.043 & 2262 & 7.19\sd{0.23} & 7.80\sd{0.13} & 588.6 \\
EfficientNet-B1~\cite{tan2019efficientnet} & 6.548 & 92.66 & 90.50 & 90.45 & 0.587 & 7.879 & 1433 & 8.44\sd{0.02} & 8.84\sd{0.10} & 849.0 \\
EfficientNetV2-B1~\cite{tan2021efficientnetv2} & 6.895 & 92.70 & 90.66 & 90.53 & 1.027 & 4.879 & 1772 & 8.30\sd{0.12} & 10.98\sd{4.02} & 592.5 \\
LeViT-128S~\cite{graham2021levit} & 7.028 & 91.64 & 89.44 & 89.15 & \textbf{0.306} & 3.357 & \textbf{4899} & 6.33\sd{0.16} & 8.92\sd{3.37} & \textbf{217.5} \\
EfficientNet-B2~\cite{tan2019efficientnet} & 7.739 & 92.62 & 90.56 & 90.49 & 0.677 & 8.832 & 1295 & 9.80\sd{0.10} & 10.20\sd{0.08} & 852.9 \\
LeViT-128~\cite{graham2021levit} & 8.465 & 92.02 & 89.95 & 89.72 & 0.408 & 4.093 & 4021 & 7.37\sd{0.11} & 7.94\sd{0.12} & 225.9 \\
ConvNeXt V2-Pico~\cite{woo2023convnextv2} & 8.567 & 91.92 & 89.60 & 89.59 & 1.374 & \textbf{2.477} & 1453 & \textbf{5.40\sd{0.20}} & \textbf{5.52\sd{0.20}} & 857.8 \\
EfficientNetV2-B2~\cite{tan2021efficientnetv2} & 8.725 & 92.82 & 90.77 & 90.70 & 1.181 & 8.980 & 1295 & 12.52\sd{0.09} & 12.81\sd{0.11} & 843.5 \\
LeViT-192~\cite{graham2021levit} & 10.198 & 92.16 & 90.05 & 89.81 & 0.661 & 4.123 & 3280 & 7.31\sd{0.26} & 7.90\sd{0.12} & 279.7 \\
\rowcolor{HybridRowShade}
\textbf{HybridRSC-L} & 8.754 & \textbf{92.94} & \textbf{91.07} & \textbf{90.82} & 1.386 & 2.632 & 2812 & 5.57\sd{0.18} & 5.75\sd{0.17} & 330.3 \\
}

\newcommand{\ControlDefinitionRows}{
\rowcolor{HybridRowShade}
A & HybridRSC-M & Gated CNN $\times 3 \rightarrow$ Attention $\times 3$ & Gated CNN $\times 2 \rightarrow$ Attention $\times 2$ \\
B & Mamba + Attention & Mamba $\times 3 \rightarrow$ Attention $\times 3$ & Mamba $\times 2 \rightarrow$ Attention $\times 2$ \\
C & Stage 3 gated & Gated CNN $\times 3 \rightarrow$ Attention $\times 3$ & Mamba $\times 2 \rightarrow$ Attention $\times 2$ \\
D & Stage 4 gated & Mamba $\times 3 \rightarrow$ Attention $\times 3$ & Gated CNN $\times 2 \rightarrow$ Attention $\times 2$ \\
E & All gated CNN & Gated CNN $\times 6$ & Gated CNN $\times 4$ \\
}

\newcommand{\ControlPerformanceRows}{
\rowcolor{HybridRowShade}
A & 3.906 & 0.644 & \textbf{91.88} & \textbf{90.83} & 90.14 & \textbf{2.499} & 4319 \\
B & 3.878 & 0.645 & 91.73 & 90.80 & 90.06 & 3.573 & 4015 \\
C & 3.885 & 0.644 & 91.58 & 90.52 & 89.87 & 2.975 & 4219 \\
D & 3.899 & 0.645 & 91.78 & 90.78 & \textbf{90.15} & 3.192 & 4114 \\
E & \textbf{3.596} & \textbf{0.585} & 91.05 & 90.10 & 89.35 & 2.571 & \textbf{4590} \\
}

\newcommand{\SeedStabilityRows}{
\textbf{HybridRSC-T} & 91.69\sd{0.03} & 89.65\sd{0.05} & 89.19\sd{0.02} \\
\textbf{HybridRSC-S} & 92.14\sd{0.05} & 90.12\sd{0.06} & 89.75\sd{0.05} \\
\textbf{HybridRSC-M} & 92.62\sd{0.04} & 90.69\sd{0.05} & 90.39\sd{0.07} \\
\textbf{HybridRSC-L} & 92.96\sd{0.03} & 91.03\sd{0.05} & 90.81\sd{0.01} \\
}

\newcommand{\GroupRows}{
\textbf{HybridRSC-M} & \textbf{96.81} & \textbf{91.95} & \textbf{82.49} \\
RSPNet-L & 96.29 & 90.99 & 81.90 \\
}

\newcommand{\CompiledRuntimeRows}{
\textbf{HybridRSC-T} & 2.485\sd{0.054} & 0.845\sd{0.006} & 5868\sd{2} & 7025\sd{4} \\
\textbf{HybridRSC-S} & 2.494\sd{0.066} & 0.876\sd{0.001} & 5230\sd{54} & 6324\sd{47} \\
\textbf{HybridRSC-M} & 2.552\sd{0.072} & 0.964\sd{0.001} & 4329\sd{37} & 5048\sd{22} \\
\textbf{HybridRSC-L} & 2.745\sd{0.089} & 1.486\sd{0.014} & 2804\sd{6} & 3146\sd{23} \\
RSPNet-L & 7.391\sd{0.255} & 1.970\sd{0.011} & 1955\sd{0} & 836\sd{0} \\
EfficientNet-B0 & 3.036\sd{0.025} & 1.701\sd{0.017} & 2130\sd{0} & 2743\sd{18} \\
EfficientNetV2-B2 & 9.099\sd{0.043} & 7.864\sd{0.005} & 1289\sd{2} & 1409\sd{5} \\
Mamba + Attn. (B) & 3.753\sd{0.073} & 1.100\sd{0.002} & 4055\sd{2} & 4739\sd{17} \\
All gated CNN (E) & 2.648\sd{0.081} & 0.891\sd{0.010} & 4648\sd{1} & 5570\sd{47} \\
}

%% file: manuscript.tex
\begin{abstract}
Camera-based road surface classification requires accurate fine-grained recognition of surface condition, material, and unevenness under tight onboard compute budgets. We present \textbf{HybridRSC}, a compact four-stage family (T, S, M, and L; 1.54--8.75\,M parameters) for 27-class road-patch classification. HybridRSC pairs high-resolution convolutional stages with two-dimensional gated depthwise-convolutional mixing and low-resolution full-map self-attention to capture local texture and broader spatial context at compact model scales. Evaluated across 25 compact models from eight families on the 49,500-patch official RSCD test split under a unified three-view protocol, HybridRSC-M (3.906\,M) achieves 92.64\% accuracy and 90.42\% Macro-F1, improving over released RSPNet-L by 0.59 and 0.69 percentage points while lowering shared-session FP32 eager GPU batch-1 latency by 66.1\% and unified end-to-end median latency by 51.1\% on an RTX~5090. HybridRSC-L (8.754\,M) reaches 92.94\% accuracy and 90.82\% Macro-F1, demonstrating favorable accuracy--efficiency trade-offs across compact budgets. Project page: \mbox{\url{https://github.com/JinboLv/HybridRSC}}.
\end{abstract}

\begin{figure}[!t]
\centering
\includegraphics[width=\columnwidth]{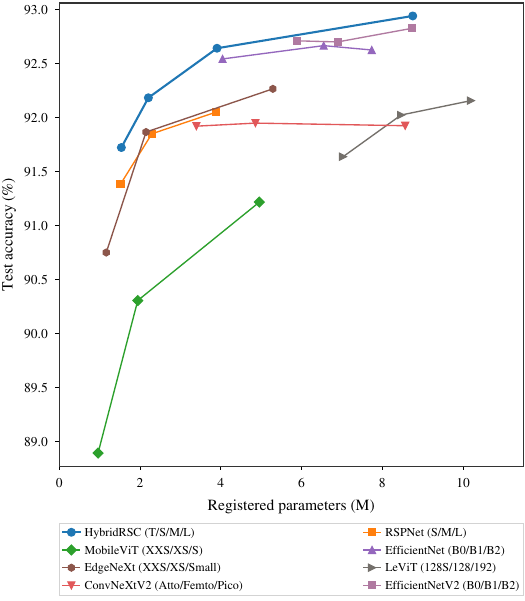}
\caption{Official RSCD test accuracy versus registered parameters across 25 compact models from eight families.}
\label{fig:family_cost}
\end{figure}

\begin{keywords}
Road surface classification, intelligent transportation systems, compact vision backbones, gated convolution, self-attention, model scaling.
\end{keywords}

\section{Introduction}
\label{sec:intro}
Road-surface classification provides intelligent transportation systems (ITS) with visual information about the driving environment, supporting both vehicle assistance and road-condition monitoring. Road-surface state influences tire--road friction, stopping distance, and stability margins~\cite{liu2025adhesion}. Unlike wheel-slip or inertial estimators that respond after tire contact~\cite{gustafsson1997slip,liu2025adhesion}, forward-looking cameras can provide preview cues for braking, stability, and suspension assistance~\cite{otoofi2024frictionsegnet,yang2023preview}. These cues can also inform road-weather monitoring and maintenance planning~\cite{wu2024winter}. The Road Surface Classification Dataset (RSCD) formalizes road-surface recognition with 27 classes~\cite{zhao2023rscd}. Compact recognition must resolve local micro-texture and broader cues such as glare or puddles under class imbalance: 2,161--79,404 training patches per class, a $36.7\times$ ratio.

The central architectural question is how to allocate local texture filtering and global spatial interaction across a compact hierarchy so that accuracy and wall-clock efficiency advance together. Standard convolutions aggregate neighborhood texture efficiently, yet require deep stacks for global context; full-map self-attention models long-range interactions directly, but incurs quadratic cost at high resolution. Hybrid hierarchies such as MambaVision~\cite{hatamizadeh2025mambavision} combine early convolutions with deep state-space mixing and attention. Evaluating their scan layers~\cite{gu2024mamba} against convolutional mixers under eager and compiled execution clarifies their practical latency cost. Likewise, lightweight road-specific models such as RSPNet~\cite{long2026rspnet} compress parameter counts through wavelet filtering and specialized blocks, but parameter and FLOP counts do not capture launch overhead or memory traffic~\cite{ma2018shufflenetv2}; efficiency therefore requires direct measurement.

We introduce \textbf{HybridRSC}, a compact gated CNN--Attention family built on a four-stage MambaVision-style macro-hierarchy~\cite{hatamizadeh2025mambavision} and motivated by MambaOut's finding that gated convolutional mixing can replace state-space recurrences in visual classification~\cite{yu2025mambaout}. HybridRSC uses residual convolutions in Stages~1--2 to preserve fine texture, replaces deep-stage state-space mixers with a 2D gated depthwise-convolutional mixer, and retains full-map self-attention exclusively in Stages~3--4 ($14\times 14$ and $7\times 7$) to bound attention complexity. Scaling base width alone yields four variants---T, S, M, and L (1.54--8.75\,M parameters)---evaluated across 25 compact models under a unified three-view protocol (Fig.~\ref{fig:family_cost}), alongside three-seed repeatability, controlled M-scale stage-replacement ablations, and attribute-level error analysis.

The main contributions of this work are:
\begin{itemize}
  \item \textbf{Compact Gated CNN--Attention Family:} Four width-scaled road-surface classifiers (HybridRSC-T/S/M/L) combining 2D gated depthwise mixing with low-resolution full-map attention in a unified four-stage hierarchy.
  \item \textbf{Multi-Metric Cross-Family Benchmark:} Protocol-aligned evaluation of 25 models from eight families measuring official-test recognition alongside GPU batch-1 latency, batch-32 throughput, peak memory, and unified three-session end-to-end latency.
  \item \textbf{Controlled Ablation and Error Analysis:} M-scale stage-replacement controls with eager and compiled runtime comparisons, three-seed repeatability across all four scales, and class-wise and attribute-level official-test error analysis.
\end{itemize}

\section{Related Work}
\label{sec:related}

\subsection{Visual Road Surface Classification}
RSCD established a million-scale benchmark uniting condition, material, and unevenness labels for camera-based driving assistance~\cite{zhao2023rscd}. Recent task-specific networks explore distinct inductive biases: RoadFormer~\cite{wang2025roadformer} couples convolution and transformer blocks via foreground--background fusion; RoadMamba~\cite{wang2025roadmamba} employs dual-branch state-space modeling with dual-attention fusion and auxiliary supervision; and RSPNet~\cite{long2026rspnet} emphasizes lightweight perception using wavelet-based filtering and efficient convolutions across S/M/L scales. However, standardized comparisons measuring recognition jointly with single-patch GPU latency, batched throughput, memory, and end-to-end image-to-label latency remain rare. HybridRSC addresses this gap directly within a compact hybrid design.

\subsection{Compact CNN and Hybrid Backbones}
Efficient CNNs reduce cost through inverted residuals and hardware-aware scaling---including MobileNetV2/V3~\cite{sandler2018mobilenetv2,howard2019mobilenetv3}, EfficientNet/V2~\cite{tan2019efficientnet,tan2021efficientnetv2}, and modernized ConvNeXt/V2 hierarchies~\cite{liu2022convnext,woo2023convnextv2}---while ShuffleNet~V2~\cite{ma2018shufflenetv2} showed that memory-access cost and operator fragmentation often govern wall-clock latency more strongly than FLOPs. Hybrid vision backbones combine convolutional stems and early stages with deep-stage global mixers: MobileViT~\cite{mehta2022mobilevit}, EdgeNeXt~\cite{maaz2022edgenext}, LeViT~\cite{graham2021levit}, FastViT~\cite{vasu2023fastvit}, and MambaVision~\cite{hatamizadeh2025mambavision}. Our benchmark compares HybridRSC against representative three-scale CNN, hybrid, and road-specific families under a common three-view evaluation policy with paired GPU timing and unified end-to-end latency measurements.

\subsection{Gated Mixing and Self-Attention}
Gated linear units modulate features element-wise~\cite{dauphin2017gated}. Selective state-space models such as Mamba~\cite{gu2024mamba} couple gating with recurrence, whereas MambaOut~\cite{yu2025mambaout} showed strong gated-CNN classification and reported a hybrid MambaOut-Attn-T variant (convolutional early stages, deep gated convolution and attention) in Table~7 of the CVPR~2025 supplementary material~\cite{yu2025mambaout}. Self-attention~\cite{vaswani2017attention,dosovitskiy2021vit,liu2021swin} complements local kernels with content-adaptive global mixing. Within a MambaVision-derived hierarchy~\cite{hatamizadeh2025mambavision}, HybridRSC focuses on 1.54--8.75\,M width scaling, sequential gated-CNN-then-attention stages, and controlled RSCD validation; our all-gated control drops attention in this hierarchy rather than reproducing MambaOut.

\section{HybridRSC Architecture}
\label{sec:method}

\begin{figure*}[!t]
\centering
\includegraphics[width=\textwidth]{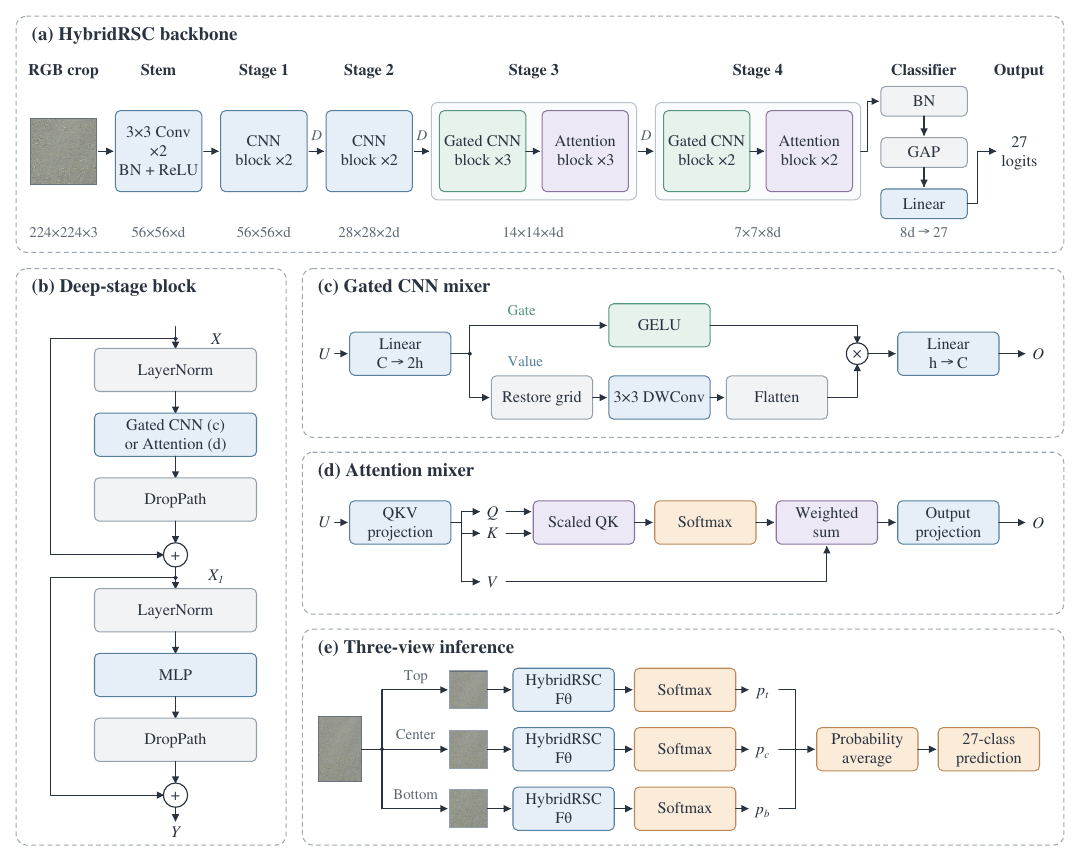}
\caption{HybridRSC macro-architecture, deep-stage residual block, 2D gated CNN and attention mixers, and three-view inference.}
\label{fig:architecture}
\end{figure*}

\subsection{Macro-Architecture}
Given a $224\times 224$ RGB crop from a road patch, HybridRSC outputs logits over $K=27$ classes (Fig.~\ref{fig:architecture}). Adapted from the MambaVision pyramid~\cite{hatamizadeh2025mambavision}, the backbone begins with a stem of two $3\times 3$ stride-2 convolutions (32 intermediate channels, each followed by Batch Normalization and ReLU), producing a $56\times 56\times d$ map. Four hierarchical stages operate at resolutions $56$, $28$, $14$, and $7$ with channel widths $(d, 2d, 4d, 8d)$ and fixed depths $(2, 2, 6, 4)$; between stages, a $3\times 3$ stride-2 convolution halves spatial resolution and doubles channels.

Stages~1 and~2 employ standard residual convolutional blocks (two $3\times 3$ convolutions with BN and an intervening GELU) to preserve fine pavement micro-texture at high resolution without quadratic attention cost. Stage~3 ($14\times 14$, $N=196$ tokens) comprises three Gated CNN blocks followed by three self-attention blocks; Stage~4 ($7\times 7$, $N=49$ tokens) comprises two Gated CNN blocks followed by two self-attention blocks. Final BN, global average pooling (GAP), and an $8d\rightarrow 27$ linear projection produce class logits.

\subsection{Deep Block and Gated CNN Mixer}
For a deep-stage token sequence $X \in \mathbb{R}^{N\times C}$, each block applies pre-normalized residual updates:
\begin{equation}
\label{eq:block}
\begin{aligned}
X_1 &= X + \mathcal{D}\!\left(\mathcal{M}(\operatorname{LN}(X))\right), \\
Y   &= X_1 + \mathcal{D}\!\left(\operatorname{MLP}(\operatorname{LN}(X_1))\right),
\end{aligned}
\end{equation}
where $\mathcal{D}$ is DropPath~\cite{huang2016stochastic}, $\mathcal{M}$ is either the Gated CNN mixer or self-attention, and $\operatorname{MLP}$ uses two linear layers with GELU and hidden width $3C$.

To avoid state-space scan layers while retaining input-dependent gating, the local mixer projects $U=\operatorname{LN}(X)$ into gate and value branches of width $h = 3C/4$:
\begin{equation}
\label{eq:gate_proj}
\begin{aligned}
\left[G,\, V\right] &= U W_{\mathrm{in}} + b_{\mathrm{in}}, \\
W_{\mathrm{in}} &\in \mathbb{R}^{C \times 2h}, \quad h = 3C/4.
\end{aligned}
\end{equation}
The value branch is restored to its $H\times W$ grid for a $3\times 3$ depthwise convolution ($\operatorname{DWConv}_{3\times 3}$), flattened, modulated element-wise by the GELU-activated gate, and projected back to $C$ channels:
\begin{equation}
\label{eq:gate_mix}
\begin{aligned}
\widetilde{V} &= \operatorname{Flatten}\!\left(\operatorname{DWConv}_{3\times 3}(\operatorname{Grid}(V))\right), \\
\mathcal{M}_{\mathrm{g}}(U) &= \left[\operatorname{GELU}(G) \odot \widetilde{V}\right] W_o + b_o.
\end{aligned}
\end{equation}
All operations use standard linear projections and 2D depthwise convolution without a 1D scan ordering. Including biases, each mixer requires
\begin{equation}
\label{eq:gate_params}
P_{\mathrm{g}} = 3Ch + 12h + C
\end{equation}
parameters with arithmetic complexity linear in $N$. Fixing $h/C=3/4$ across all scales keeps the full M-scale model size close to its Mamba--Attention control ($3.906$\,M vs.\ $3.878$\,M parameters) without per-width tuning.

\subsection{Low-Resolution Full-Map Attention}
To integrate distant patch evidence---such as water reflections, tire tracks, and roughness transitions---the second half of Stages~3 and~4 applies multi-head scaled dot-product self-attention~\cite{vaswani2017attention}:
\begin{equation}
\label{eq:attn}
\begin{aligned}
A &= \operatorname{softmax}\!\left(Q K^{\top}/\sqrt{d_h}\right), \\
Z &= A V,
\end{aligned}
\end{equation}
where $Q$, $K$, and $V$ are biased linear projections of $\operatorname{LN}(X)$ (as is the output projection) and $d_h$ is the head dimension. No explicit positional encoding is added; at $224\times 224$ input resolution, the $14\times 14$ and $7\times 7$ maps are attended globally without window partitioning. Placing gated local mixing before attention enriches each token with neighborhood texture first, while restricting attention to $N \le 196$ keeps the scaled dot-product attention operations alone to 7.3\%, 6.3\%, 5.0\%, and 3.5\% of total per-crop FLOPs in HybridRSC-T, S, M, and L, respectively (excluding QKV and output linear projections).

\subsection{Width-Based Scaling (T/S/M/L)}
Table~\ref{tab:family} defines Tiny, Small, Medium, and Large solely by scaling base width $d \in \{20, 24, 32, 48\}$ while holding depths $(2,2,6,4)$, kernels, $h/C=3/4$, and MLP ratio $3$ fixed. Attention heads scale with channel width ($d_h=40$ for T; $d_h=32$ for S/M/L), spanning 1.537--8.754\,M parameters and 0.274--1.386\,GFLOPs per crop.

\begin{table}[!t]
\centering
\caption{HybridRSC Family Architectural Configurations}
\label{tab:family}
\footnotesize
\renewcommand{\arraystretch}{1.10}
\setlength{\tabcolsep}{3.2pt}
\begin{tabular}{@{}lrrrr@{}}
\toprule
Setting & \textbf{T} & \textbf{S} & \textbf{M} & \textbf{L} \\
\midrule
Base width $d$ & 20 & 24 & 32 & 48 \\
Stage 1 / 2 channels & 20 / 40 & 24 / 48 & 32 / 64 & 48 / 96 \\
Stage 3 / 4 channels & 80 / 160 & 96 / 192 & 128 / 256 & 192 / 384 \\
Stage 3 / 4 heads & 2 / 4 & 3 / 6 & 4 / 8 & 6 / 12 \\
Stage depths & \multicolumn{4}{c}{$(2,\, 2,\, 6,\, 4)$} \\
MLP expansion & \multicolumn{4}{c}{$3$} \\
\midrule
Parameters (M) $\downarrow$ & 1.537 & 2.206 & 3.906 & 8.754 \\
GFLOPs per crop $\downarrow$ & 0.274 & 0.380 & 0.644 & 1.386 \\
SDPA-only share (\%) & 7.3 & 6.3 & 5.0 & 3.5 \\
\bottomrule
\end{tabular}
\end{table}

\subsection{Loss and Three-View Inference}
From the normalized Stage~4 map $F$, global average pooling feeds the linear classifier:
\begin{equation}
\label{eq:cls}
z = W_c\!\left(\frac{1}{H_4 W_4}\sum_{i,j} F_{ij}\right) + b_c.
\end{equation}
To counter RSCD's $36.7\times$ class imbalance without post-hoc reweighting, training uses Balanced Softmax~\cite{ren2020balanced} with training-split class counts $n_c$:
\begin{equation}
\label{eq:bsm}
\mathcal{L}(z, y) = -\log\frac{n_y \exp(z_y)}{\sum_{c=1}^{K} n_c \exp(z_c)},
\end{equation}
and ordinary softmax is applied to logits at inference.

Because RSCD patches are vertically elongated (typically $240\times 360$), a single center crop omits near- and far-field cues, and train--test crop geometry affects accuracy~\cite{touvron2019fixres}. Every model is therefore evaluated with a fixed three-view policy: bicubic resizing of the shorter side to 256 pixels, followed by horizontally centered $224\times 224$ crops at the top, center, and bottom positions. Shared network weights yield probability vectors $p_t$, $p_c$, and $p_b$, fused via
\begin{equation}
\label{eq:three_view}
p = \tfrac{1}{3}\left(p_t + p_c + p_b\right), \qquad \widehat{y} = \arg\max_k p_k.
\end{equation}
Single-view coverage analysis evaluates $p_c$ alone on the identical checkpoint.

\section{Experimental Protocol}
\label{sec:protocol}

\subsection{Dataset and Recognition Metrics}
All experiments follow the official RSCD split~\cite{zhao2023rscd}: 958,941 training, 19,860 validation, and 49,500 test patches across 27 classes (training support 2,161--79,404). We report Top-1 Accuracy, Macro-Recall, and Macro-F1:
\begin{equation}
\label{eq:metrics}
\begin{aligned}
\operatorname{MacroR}  &= \frac{1}{K}\sum_c \frac{\mathrm{TP}_c}{\mathrm{TP}_c + \mathrm{FN}_c}, \\
\operatorname{MacroF1} &= \frac{1}{K}\sum_c \frac{2\,\mathrm{TP}_c}{2\,\mathrm{TP}_c + \mathrm{FP}_c + \mathrm{FN}_c}.
\end{aligned}
\end{equation}
Accuracy reflects patch-level correctness, whereas Macro-Recall and Macro-F1 weight all 27 classes equally to expose rare-class performance.

\subsection{Training and Checkpoint Selection}
Except for author-released RSPNet checkpoints~\cite{rspnetcode}, all benchmarked backbones and stage controls are trained from random initialization (no external pretraining or distillation) for 60 epochs on one GPU per run, with actual and effective batch size 256 (accumulation~1) and seed 3407. HybridRSC-T/S/M/L are additionally trained independently with seeds 3408 and 3409 for repeatability analysis.

Optimization uses AdamW~\cite{loshchilov2019adamw} (backbone LR $5\times 10^{-4}$, classifier LR $10^{-3}$, weight decay 0.05), five warm-up epochs, cosine decay to $10^{-6}$~\cite{loshchilov2017sgdr}, global gradient clipping at 5.0, BF16 mixed precision, and maximum DropPath rate 0.1~\cite{huang2016stochastic}. Augmentation applies random resized square crops (area ratio 0.45--0.65), horizontal flips ($p=0.5$), color jitter $(0.15, 0.15, 0.10, 0.02)$, and ImageNet normalization. Checkpoints are selected on the validation split by three-view Macro-F1 (ties broken by lower validation NLL) using raw weights without EMA, then fixed for all test, timing, and single-view evaluations.

\subsection{Benchmark Scope and Controls}
Table~\ref{tab:external} benchmarks 25 compact models across eight complete families (each with at least three measured scales): HybridRSC, RSPNet, MobileViT, EdgeNeXt, EfficientNet, EfficientNetV2, ConvNeXt~V2, and LeViT. General-purpose baselines keep native \texttt{timm}~1.0.24 graphs~\cite{timmcode} with 27-class linear heads. Models are grouped by registered parameter count into Tiny ($\le 1.8$\,M), Small ($1.8$--$3.0$\,M), Medium ($3.0$--$5.5$\,M), and Large ($5.5$--$11.0$\,M); bold numbers denote the best value (including ties) within each budget group, and HybridRSC names are bolded independently.

The M-scale controlled study (Table~\ref{tab:controls}) evaluates five variants sharing identical stem, shallow stages, depths, classifier, and training recipe on the 19,860-patch validation split: HybridRSC-M (\textbf{A}), row-scan Mamba--Attention (\textbf{B}, using MambaVision's mixer with \texttt{mamba-ssm}'s fused CUDA selective scan), Stage-3-only gated (\textbf{C}), Stage-4-only gated (\textbf{D}), and all-gated CNN (\textbf{E}, which also replaces attention).

\begin{table*}[!t]
\centering
\caption{Official RSCD Test Recognition (49,500 Patches) and Inference Efficiency Across 25 Compact Models}
\label{tab:external}
\fontsize{8}{9.2}\selectfont
\renewcommand{\arraystretch}{1.04}
\setlength{\tabcolsep}{0.9pt}
\begin{tabular}{@{}lcccccccccc@{}}
\toprule
Model & Params $\downarrow$ & Acc. $\uparrow$ & Macro-R $\uparrow$ & Macro-F1 $\uparrow$ & GFLOPs $\downarrow$ & GPU B1 $\downarrow$ & GPU B32 $\uparrow$ & E2E med. $\downarrow$ & E2E P95 $\downarrow$ & Peak mem. $\downarrow$ \\
 & (M) & (\%) & (\%) & (\%) & / crop & (ms) & (img/s) & B1 (ms) & B1 (ms) & B32 (MiB) \\
\midrule
\ExternalComparisonRows
\bottomrule
\end{tabular}
\end{table*}

\subsection{Cost and Runtime Accounting}
Parameter counts include all registered parameters (including fixed wavelet filters in RSPNet). Per-crop GFLOPs use \texttt{fvcore} (one operation per FMA) across convolutions, linear layers, normalization, pooling, and custom attention counters, excluding standalone activations and elementwise ops.

GPU-input timing uses RTX~5090 GPUs under FP32 eager execution (TF32 disabled), covering device-resident execution, softmax, view fusion, dispatch, and synchronization. B1 and B32 count \emph{source patches} (B32 runs 96 crops in chunks of 64 and 32). HybridRSC and RSPNet share one timing session (30 warm-up, 40 timed iterations over four blocks). Native \texttt{timm} models are paired with HybridRSC-M; reductions use median within-session block ratios, rather than ratios of the separate-session absolute latencies in Table~\ref{tab:external}. Stage controls (Table~\ref{tab:controls}) share an interleaved GPU session (360 observations over four rounds). Peak B32 memory is PyTorch's maximum allocated tensor memory.

Unified E2E B1 timing benchmarks all 25 models on one RTX~5090 across three fresh-process sessions over 1,080 stratified test patches (40/class, seed-3834 order; warm cache, two CPU threads, one interop thread), covering JPEG decoding, preprocessing, transfer, inference, fusion, and CPU label return across four interleaved rounds flanked by HybridRSC-M references ($\ge 100$ warm-up predictions and 1\,s warm-up). Table~\ref{tab:external} reports means and sample SDs of the three session medians and P95 latencies.

\RunInHeading{Paired test uncertainty}
We align predictions by patch ID and apply an exact two-sided McNemar test to Accuracy, with Holm correction over three comparisons: M versus RSPNet-L, M versus EfficientNet-B0, and L versus EfficientNetV2-B2. Paired bootstrap resampling within each true class (10,000 replicates, seed 3407) gives marginal 95\% percentile intervals for Accuracy and Macro-F1 differences.

\section{Results and Analysis}
\label{sec:results}

\subsection{Official-Test Recognition and Cost}
Table~\ref{tab:external} and Fig.~\ref{fig:family_cost} report results on the 49,500-patch official RSCD test split. Within each reported parameter tier, HybridRSC has the highest point estimates of Accuracy, Macro-Recall, and Macro-F1 while maintaining low single-patch latency, high batched throughput, and compact memory footprints.

At the \textbf{T and S budgets}, HybridRSC has the best point estimates on every recognition and measured GPU/E2E runtime metric within each group. HybridRSC-T gains 0.34\,pp accuracy and 0.44\,pp Macro-F1 over released RSPNet-S, with 61.0\% lower shared-session eager B1 latency and $2.12\times$ B32 throughput. HybridRSC-S improves Macro-F1 by 0.43\,pp over RSPNet-M and 0.30\,pp over EdgeNeXt-XS. EdgeNeXt-XXS and RSPNet-M use fewer GFLOPs than the corresponding HybridRSC widths, but have higher measured eager latency.

At the \textbf{M budget}, HybridRSC-M reaches 92.64\% accuracy and 90.42\% Macro-F1 with the group's highest B32 throughput and lowest peak memory. Relative to released RSPNet-L, it gains 0.59/0.69\,pp Accuracy/Macro-F1, reduces shared-session eager B1 latency by 66.1\% (2.429 vs.\ 7.164\,ms) and unified E2E B1 median latency by 51.1\% (5.33 vs.\ 10.90\,ms), and uses 43.4\% less peak memory. Compared with EfficientNet-B0, its Macro-F1 is 0.16\,pp higher, within-session paired eager GPU B1 latency is 19.8\% lower, and peak memory is 62.9\% lower. ConvNeXt~V2-Atto trades 0.90\,pp lower Macro-F1 for lower B1 latency (2.063\,ms GPU, 4.99\,ms E2E).

At the \textbf{L budget}, HybridRSC-L has the highest recognition point estimates across the 25 models: 92.94\% accuracy and 90.82\% Macro-F1. Its point estimates are 0.12\,pp higher than nearly size-matched EfficientNetV2-B2 in both metrics while reducing E2E latency by 55.5\% and peak memory by 60.8\%. ConvNeXt~V2-Pico has lower B1 latency at a 1.23\,pp Macro-F1 deficit; LeViT-128S leads L-group B32 throughput and peak memory at a 1.67\,pp deficit. Scaling HybridRSC-M to L raises Macro-F1 by 0.40\,pp with 8.4\% higher eager B1 latency, while B32 throughput drops 35.0\%; the choice depends on the required recognition--throughput balance.

\RunInHeading{Paired recognition comparisons}
Against RSPNet-L, M gains 0.59\,pp Accuracy [0.38, 0.81] and 0.69\,pp Macro-F1 [0.40, 1.01], with adjusted $p=3.46{\times}10^{-7}$. Against EfficientNet-B0, M's differences are 0.10\,pp [$-0.09$, 0.29] and 0.16\,pp [$-0.11$, 0.45]; L versus EfficientNetV2-B2 gives 0.12\,pp [$-0.07$, 0.30] and 0.12\,pp [$-0.15$, 0.38]. Both latter adjusted $p$ values are 0.471. Their small recognition gaps are therefore inconclusive; the measured runtime (eager and compiled) and memory differences provide the clearer distinction.

\subsection{Multi-Seed Repeatability}
\label{sec:seed_stability}
Table~\ref{tab:seed_stability} aggregates official-test performance over three independent training seeds (3407, 3408, 3409) per scale, each trained from scratch and selected by validation Macro-F1. Within-scale sample SD remains tight (0.03--0.05\,pp in accuracy; 0.01--0.07\,pp in Macro-F1), while consecutive widths advance by 0.42--0.64\,pp in mean Macro-F1, confirming consistent monotonic scaling.

\begin{table}[!ht]
\centering
\caption{Three-Seed Official-Test Repeatability (Mean $\pm$ SD)}
\label{tab:seed_stability}
\footnotesize
\renewcommand{\arraystretch}{1.10}
\setlength{\tabcolsep}{4pt}
\begin{tabular}{@{}lccc@{}}
\toprule
Model & Acc. (\%) $\uparrow$ & Macro-R (\%) $\uparrow$ & Macro-F1 (\%) $\uparrow$ \\
\midrule
\SeedStabilityRows
\bottomrule
\end{tabular}
\end{table}

\begin{table*}[!t]
\centering
\caption{Controlled M-Scale Stage-Replacement Study on the RSCD Validation Split (19,860 Patches)}
\label{tab:controls}
\footnotesize
\renewcommand{\arraystretch}{1.08}
\setlength{\tabcolsep}{4.5pt}
\newsavebox{\ControlCostPanel}
\newsavebox{\ControlDefZero}
\sbox{\ControlCostPanel}{%
\begin{tabular}{lccccccc}
\toprule
\multicolumn{8}{l}{\textbf{(b) Validation performance and interleaved GPU inference cost}}\\[2pt]
ID & Params $\downarrow$ & GFLOPs $\downarrow$ & Acc. $\uparrow$ & Macro-R $\uparrow$ & Macro-F1 $\uparrow$ & GPU B1 latency $\downarrow$ & GPU B32 throughput $\uparrow$ \\
 & (M) & / crop & (\%) & (\%) & (\%) & (ms) & (img/s) \\
\midrule
\ControlPerformanceRows
\bottomrule
\end{tabular}%
}
\begingroup
\setlength{\tabcolsep}{0pt}%
\sbox{\ControlDefZero}{%
\begin{tabular}{llll}
ID & Variant & Stage 3 ($14\times 14$, 196 tokens) & Stage 4 ($7\times 7$, 49 tokens) \\
A & HybridRSC-M & Gated CNN $\times 3 \rightarrow$ Attention $\times 3$ & Gated CNN $\times 2 \rightarrow$ Attention $\times 2$ \\
B & Mamba + Attention & Mamba $\times 3 \rightarrow$ Attention $\times 3$ & Mamba $\times 2 \rightarrow$ Attention $\times 2$ \\
\end{tabular}%
}%
\setlength{\tabcolsep}{\dimexpr(\wd\ControlCostPanel-\wd\ControlDefZero)/8\relax}%
\begin{tabular}{llll}
\toprule
\multicolumn{4}{l}{\textbf{(a) Variant definitions (shared Stages~1--2 CNN blocks and $(2,2,6,4)$ depths)}}\\[2pt]
ID & Variant & Stage 3 ($14\times 14$, 196 tokens) & Stage 4 ($7\times 7$, 49 tokens) \\
\midrule
\ControlDefinitionRows
\bottomrule
\end{tabular}%
\endgroup
\par\vspace{4pt}
\usebox{\ControlCostPanel}
\end{table*}

\subsection{M-Scale Stage-Replacement Controls}
\label{sec:stage_controls}
Table~\ref{tab:controls} evaluates variants A--E on the 19,860-patch validation split in a dedicated interleaved GPU session.

Replacing deep-stage row-scan Mamba (\textbf{A} vs.\ \textbf{B}) keeps compute nearly unchanged (0.644 vs.\ 0.645\,GFLOPs) and reduces eager B1 latency by 30.1\% (3.573 to 2.499\,ms), with 7.6\% higher B32 throughput and validation Macro-F1 of 90.14\% versus 90.06\%. Stage-3-only replacement (\textbf{C}) gives 2.975\,ms and 89.87\% Macro-F1; Stage-4-only replacement (\textbf{D}) gives 3.192\,ms and 90.15\%. Joint replacement has the highest validation accuracy and lowest eager latency among these five controls.

All-gated \textbf{E} removes 0.310\,M parameters and 9.2\% of FLOPs, increasing B32 throughput by 6.3\%, but reduces validation Macro-F1 by 0.79\,pp to 89.35\%. Its slightly higher eager B1 latency (2.571 vs.\ 2.499\,ms) motivates checking this ordering under compilation.

% BEGIN completed compiler study (generated from fixed protocol)
\subsection{Sensitivity to Compilation}
\label{sec:compiled}
We compare FP32 eager with PyTorch 2.12.1 Inductor (\texttt{torch.compile}, \texttt{reduce-overhead}, full graph; CUDA~13.0) on one RTX~5090, with TF32 disabled and unchanged weights. Processes bind to two GPU-local Xeon Gold 6530 cores with two CPU threads. Each model has three fresh-process repetitions; four rounds alternate backends, with 50 timed calls per round after at least 100 warm-up calls and one second of warm-up. B1/B32 retain the same three-view scope and 64-crop chunk limit. Compilation time is excluded; the native Mamba CUDA scan is registered as an opaque operator. Predictions agree on 64 real patches (probability discrepancy below $10^{-4}$). Table~\ref{tab:compiled} reports means and sample SDs of session medians and the corresponding B32 throughput.

\begin{table}[!t]
\centering
\caption{FP32 GPU Runtime With and Without Compilation}
\label{tab:compiled}
\footnotesize
\renewcommand{\arraystretch}{1.08}
\setlength{\tabcolsep}{2.2pt}
\newsavebox{\CompiledTblBox}
\sbox{\CompiledTblBox}{%
\begin{tabular}{@{}lcccc@{}}
\toprule
& \multicolumn{2}{c}{B1 latency (ms) $\downarrow$} & \multicolumn{2}{c}{B32 (img/s) $\uparrow$} \\
\cmidrule(lr){2-3}\cmidrule(l){4-5}
Model & Eager & Compiled & Eager & Compiled \\
\midrule
\CompiledRuntimeRows
\bottomrule
\end{tabular}%
}
\usebox{\CompiledTblBox}\\[2pt]
\parbox{\wd\CompiledTblBox}{\scriptsize\centering\textit{Note:} Dedicated compiler sessions; eager timings differ from Table~\ref{tab:external}.}
\end{table}

With compilation, GPU-input B1 latency is 0.964\,ms for HybridRSC-M versus 1.970\,ms for RSPNet-L (51.1\% lower) and 1.70\,ms for EfficientNet-B0 (43.3\% lower). L reaches 1.49\,ms versus 7.86\,ms for EfficientNetV2-B2 (81.1\% lower). M lowers B1 latency by 12.4\% relative to Mamba control B (1.10\,ms), with 6.5\% higher B32 throughput. Against all-gated E (0.89\,ms), M adds 8.1\% B1 latency and 0.79\,pp validation Macro-F1. Rankings depend on compilation and batch size: RSPNet-L's B1 latency falls, while its B32 throughput drops from 1955 to 836\,img/s.
% END completed compiler study

\subsection{Class-Wise and Error Analysis}
\label{sec:error_analysis}
\begin{figure}[!t]
\centering
\includegraphics[width=\columnwidth]{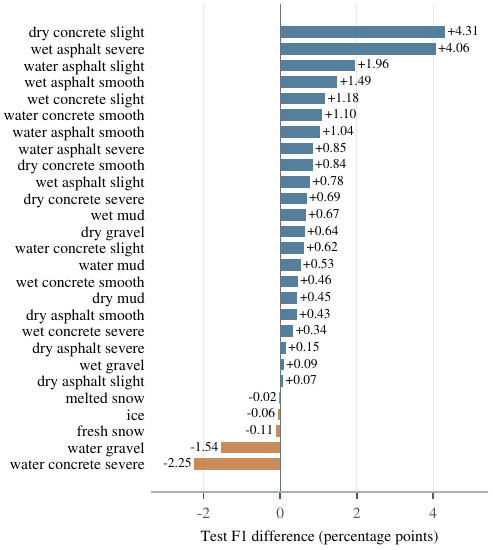}
\caption{Per-class test F1 difference (HybridRSC-M minus released RSPNet-L) across all 27 RSCD classes.}
\label{fig:classwise}
\end{figure}

Fig.~\ref{fig:classwise} compares the fixed HybridRSC-M and released RSPNet-L checkpoints on all 49,500 official test patches. HybridRSC-M improves F1 in 22 of 27 classes, led by \emph{dry concrete slight} ($+4.31$\,pp), \emph{wet asphalt severe} ($+4.06$\,pp), and \emph{water asphalt slight} ($+1.96$\,pp). It trails most on \emph{water concrete severe} ($-2.25$\,pp) and \emph{water gravel} ($-1.54$\,pp). Table~\ref{tab:groups} averages per-class test F1 within nine-class groups defined by training frequency. Gains are 0.52, 0.97, and 0.60\,pp for Head, Medium, and Tail, respectively; HybridRSC-M retains a 14.32\,pp Head-to-Tail gap.

\begin{table}[!t]
\centering
\caption{Test Macro-F1 (\%) by Training-Class Frequency}
\label{tab:groups}
\footnotesize
\renewcommand{\arraystretch}{1.10}
\setlength{\tabcolsep}{7pt}
\begin{tabular}{@{}lccc@{}}
\toprule
Model & Head (9) $\uparrow$ & Medium (9) $\uparrow$ & Tail (9) $\uparrow$ \\
\midrule
\GroupRows
\bottomrule
\end{tabular}
\end{table}

Decomposing all 3,495 errors of HybridRSC-L on the 49,500 official test patches using RSCD's official three-attribute mapping (\emph{condition}, \emph{material}, \emph{unevenness}, where winter classes differ only in condition) reveals a clear error structure: \textbf{47.6\%} (1,665) are unevenness-only confusions within the same material and condition---led by \emph{dry concrete slight} $\rightarrow$ \emph{severe} (303/2,350 source-class patches, 12.9\%) and its reverse (208/2,350, 8.9\%), plus \emph{water concrete slight} $\rightarrow$ \emph{severe} (89/800, 11.1\%); \textbf{26.1\%} (912) are condition-only confusions concentrated on \emph{water-covered} $\leftrightarrow$ \emph{wet} boundaries (e.g., smooth concrete: 148 and 100 patches); \textbf{13.6\%} (475) are material-only errors (chiefly \emph{mud} $\leftrightarrow$ \emph{gravel}); and \textbf{12.7\%} (443) involve multiple attributes. On the three winter surface classes, official-test recognition exceeds 99.5\% F1: \emph{ice} reaches 99.64\% (99.74\% recall), \emph{fresh snow} 99.66\%, and \emph{melted snow} 99.51\%.

\subsection{Single- vs.\ Three-View Coverage}
\label{sec:input_coverage}
Three views raise fixed-checkpoint HybridRSC-M validation accuracy/Macro-F1 by 1.30/1.47\,pp. Official-test gains are 1.31/1.54\,pp for T, 1.08/1.30\,pp for S, 1.05/1.25\,pp for M, and 1.04/1.24\,pp for L (computed from unrounded metrics). Batching the crops adds 0.9--11.4\% eager B1 latency across TSML, despite tripling crop evaluations, but reduces B32 throughput by factors of 2.33--2.67. These gains combine vertical coverage with probability averaging; every model in Table~\ref{tab:external} uses the same three-view policy.

\section{Discussion and Limitations}
\label{sec:discussion}
Recognition, memory, and runtime favor different choices: L has the highest recognition point estimates, whereas smaller HybridRSC widths offer higher batched throughput and lower memory use. FLOPs alone do not predict these trade-offs, and the compiler comparison shows that runtime rankings depend on execution settings rather than architecture alone.

Only HybridRSC has three independent training seeds. Paired test intervals condition on fixed checkpoints and class counts; patch-level resampling does not capture training variation or possible within-route dependence. Controls A and E differ by 0.310\,M parameters, so their F1 gap does not isolate attention at equal capacity. RSPNet uses author-released weights, while the other 22 models share our 60-epoch recipe without per-model tuning. Runtime covers one GPU family and FP32 backends; compilation measures an execution change, not the contribution of individual kernels. E2E P95 SDs of 3.37--4.02\,ms for EfficientNetV2-B1, EdgeNeXt-XS, and LeViT-128S also limit fine tail-latency rankings.

RSCD contains pre-cropped patches; E2E timing measures warm-cache JPEG-to-label execution, excluding camera acquisition and vehicle control. Deployment still requires full-frame ROI selection, cross-route and cross-camera evaluation, and measurements on automotive hardware. Appearance labels provide visual cues rather than measured friction. Split manifests, configurations, checkpoints, and evaluation scripts are retained for reproducibility.

\ReserveConclusionSpace
\section{Conclusion}
\label{sec:conclusion}
\looseness=-1
HybridRSC combines high-resolution convolution, 2D gated local mixing, and low-resolution self-attention in a compact family for road-surface classification. Across three independent training seeds, HybridRSC-M achieves $(92.62\pm0.04)\%$ accuracy and $(90.39\pm0.07)\%$ Macro-F1, while HybridRSC-L reaches $(92.96\pm0.03)\%$ and $(90.81\pm0.01)\%$, respectively. Paired test analysis supports M's recognition gains over released RSPNet-L. Under FP32 compilation, M processes a three-view patch in 0.96\,ms, compared with 1.97\,ms for RSPNet-L. Error analysis identifies fine-grained surface unevenness as a key challenge for further improvement. The balance of recognition accuracy, inference latency, and memory use makes HybridRSC a promising candidate for road-surface perception on resource-constrained onboard platforms.